\documentclass{article}
\usepackage{styles/iclr2027_conference,times}

\iclrfinalcopy

\usepackage{xcolor}

\usepackage{graphicx}
\usepackage{booktabs}
\usepackage{wrapfig}
\usepackage{amsmath}
\usepackage[colorlinks=true,allcolors=blue]{hyperref}
\usepackage{url}
\usepackage[capitalize]{cleveref}
\crefname{section}{Sec.}{Secs.}
\crefname{table}{Tab.}{Tabs.}
\crefname{figure}{Fig.}{Figs.}

\title{Choosing the Right Evidence for Visual State Tracking}

\author{Noel Elias, Koome Murungi \& Guowei Zhang \\
Carnegie Mellon University \\
\texttt{\{noele,kmurungi,guoweizh\}@andrew.cmu.edu}
}

\begin{document}
\maketitle

\begin{abstract}
Visual state tracking requires models to follow objects and their changing attributes over time, a setting where open-weight vision-language models (VLMs) still struggle on the VSTAT benchmark. We study two approaches: (i) combining a VLM with segmentation-based tracking; and (ii) query-adaptive frame selection and counting by parts without external tools. Ablations confirm that frame selection and counting each matter.
Code is available at \url{https://github.com/noelkelias/visual-state-tracking}.
\end{abstract}

\section{Introduction}
\label{sec:intro}

\paragraph{Motivation.}

Understanding how object states evolve over time remains a challenge for vision-language models. Beyond recognizing objects in individual frames, visual state tracking requires identifying entities, recognizing state changes, maintaining consistent object identities, and updating scene representations over time. We study these challenges using the VSTAT benchmark~\citep{vstat2026}, which evaluates models on questions involving object counts, locations, attributes, and structured states across video clips. Despite recent advances in vision-language models (VLMs), a substantial gap remains between model and human performance, particularly in event recognition and entity association.

These capabilities matter in robotics, where agents must track objects and monitor changes in their surroundings to perform tasks reliably. For example, a robot manipulating objects needs to track their locations, determine whether an action succeeded, and update its understanding of the scene before acting again.

\paragraph{Relevant literature.}
\label{sec:related}

VSTAT~\citep{vstat2026} identifies event recognition, entity association,
and state update as major challenges for multimodal large language
models (MLLMs), and finds that existing agentic approaches do not
readily resolve these failures.
VideoAgent~\citep{fan2024videoagent} combines structured event and object
memories with tool use, while Active Video
Perception~\citep{wang2025avp} iteratively acquires query-relevant evidence
through planning, observation, and reflection.
Complementing these approaches, TCOW~\citep{vanhoorick2023tcow} studies
object tracking through occlusion and containment.
Across our settings, we ask which representation of space a VLM should rely on, and when:
sampled frames or explicit object tracks.

\paragraph{Problem formulation.}
We formulate visual state tracking as inferring scene information from a sequence of video frames. Given a video $V = (I_1, I_2, \ldots, I_T)$ and a natural-language query $q$, the goal is to predict an answer $\hat{y} = f(V,q)$ that accurately reflects the relevant objects and their states. This requires integrating visual evidence across time while maintaining consistent object identities and tracking state changes. We use VSTAT to evaluate these capabilities and investigate methods for improving open-weight vision-language models.

\section{Adaptive State Tracking}
\label{sec:adaptive_tracking}

A VLM can answer questions about a video by looking at a few selected frames, but this can fail when the answer depends on how objects move. For example, identical cups cannot be distinguished by appearance alone. Rather than relying entirely on a VLM, we combine it with computer vision tools that are better suited to tracking movement. This allows us to follow objects throughout the video instead of trying to infer their movements from a few snapshots. However, tracking is more expensive than sampling frames, so we also investigate when it is worth using.

\paragraph{Approach.}

\paragraph{Finding and tracking objects}
We first use a VLM (Qwen2.5-VL) to find each cup and provide its bounding box. A traditional brightness-based detector struggled to separate white cups from the table, while the VLM can recognise objects by category. We also ensure that boxes are far enough apart to avoid detecting the same cup twice.

We use these boxes as prompts for SAM~2.1~\citep{ravi2024sam2}, which produces a mask for each cup in every frame. We represent each cup by the centre of its mask (centroid). Box prompts work better than point prompts for white cups on a white table, where boundaries are difficult to distinguish. We also apply CLAHE to the lightness channel to make faint boundaries easier to see. Since SAM~2.1 loads the entire video into memory, we split videos into shorter sections and pass masks between sections to maintain object identities.

\paragraph{Answering questions}
We use the tracks to answer questions about object positions. For example, a cup's left-to-right order gives its position relative to the other cups, even if the camera or table moves. However, position tracks alone cannot answer questions about appearance.

\begin{wraptable}{r}{0.42\linewidth}
\vspace{-10pt}
\centering\small
\begin{tabular}{lc}
\toprule
shell game, $n{=}50$ & acc. \\
\midrule
VLM, best of $8$--$64$ frames & $48.1$ \\
Ours, $6$\,fps & $32.0$ \\
Ours, $6$\,fps, larger segmenter & $60.0$ \\
\textbf{Ours, $24$\,fps} & $\mathbf{100.0}$ \\
\addlinespace[2pt]
Ours, pointed at the wrong cup & $0.0$ \\
Ours, first frame only & $16.7$ \\
Ours, shuffled final order & $16.7$ \\
\bottomrule
\end{tabular}
\caption{Answer prior $42$, chance $33.3$.}
\label{tab:shell}
\end{wraptable}
\paragraph{Results.}

Our method correctly answers every shell-game video, compared with $48.1\%$ for the VLM baseline. Frame rate matters more than segmenter size: a larger segmenter at $6$\,fps reaches $60\%$, while increasing the frame rate to $24$\,fps brings accuracy to $100\%$. Since the cups look identical, the tracker must match each cup between frames. If a cup moves too far between frames (roughly its own width), the tracker can mistake it for another cup and lose its identity. Using more frames makes these mistakes less likely. As a further check, pointing the read-out at the wrong cup drops accuracy to $0\%$, suggesting that the method follows the correct cup rather than guessing the most common answer.

\paragraph{Robotics evaluation.}
\label{sec:robotics}

\begin{figure}[tb]
\centering\small
\begin{minipage}[t]{0.48\linewidth}
\centering
  
  \includegraphics[width=0.68\linewidth]{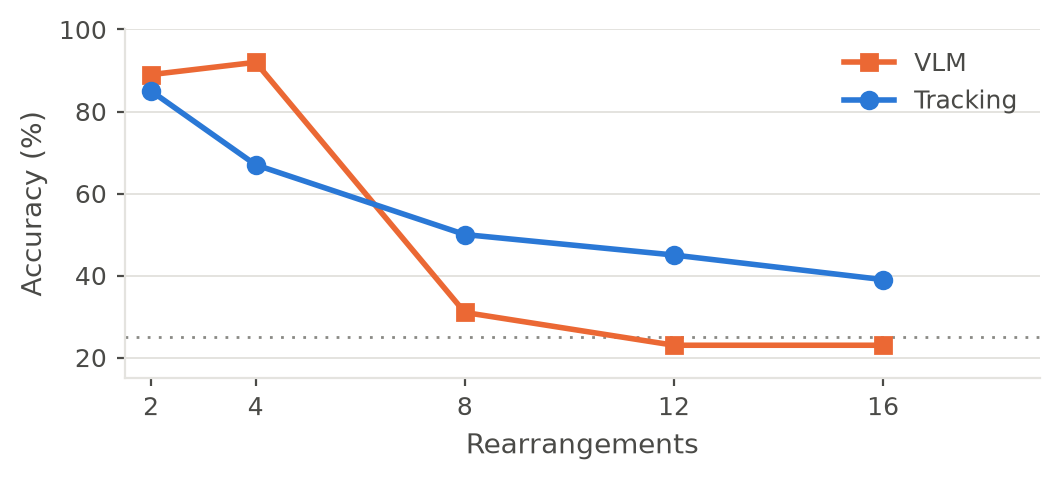}
  \caption{Simulated work cell, $n{=}100$ per point. Chance $25\%$ (dotted).}
  \label{fig:harder}
\end{minipage}\hfill
\begin{minipage}[t]{0.48\linewidth}
\centering
  
  \includegraphics[width=0.68\linewidth]{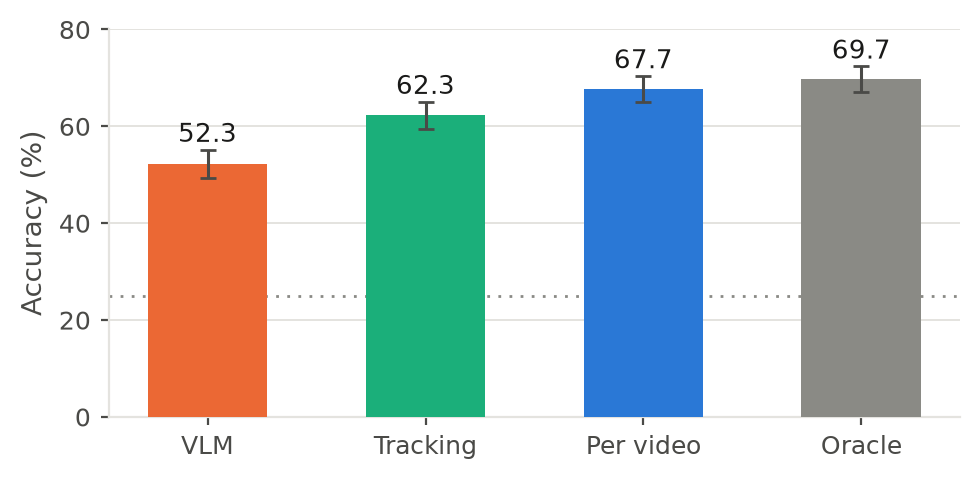}
  \caption{Per-video selection, pooled $n{=}300$ over six seeds.}
  \label{fig:router}
\end{minipage}
\end{figure}

The shell game shows that tracking can work well, but not when it is better than sampling frames. To investigate this, we built a simulated work cell with four identical parts that are moved between fixtures. The camera also moves, and a gripper sometimes blocks the parts. The task is to identify which fixture contains a particular part.

As shown in \cref{fig:harder}, sampling frames works better with fewer rearrangements, but its accuracy drops towards chance as more movements happen between sampled frames. Tracking becomes more useful as tasks get harder, outperforming sampling by $19$, $22$, and $16$ percentage points at $8$, $12$, and $16$ rearrangements, respectively. Neither approach is always better.

We therefore developed a method to choose between the two approaches for each video. It estimates task difficulty by measuring changes between consecutive frames. Each time a part is moved, it usually causes a noticeable change, allowing us to estimate the number of rearrangements. We tune the decision threshold using held-out videos generated with a different random seed.

The selector achieves $67.7\%$ accuracy, compared with $62.3\%$ for always tracking and $52.3\%$ for always sampling. It also comes within two percentage points of an oracle that knows the true difficulty of each video (\cref{fig:router}). Paired exact McNemar tests show significant improvements over the VLM ($p{=}2\times10^{-6}$) and always tracking ($p{=}0.014$). The improvement also persisted across three additional random seeds on held-out data.
\section{Query-Adaptive Frame Selection}
\label{sec:frame_selection}

In contrast to \cref{sec:adaptive_tracking}, \cref{sec:frame_selection,sec:counting} add no external tools and only change which frames the VLM sees and how it is queried, which allows them to be evaluated on the whole benchmark. We use Qwen3-VL-4B-Instruct~\citep{qwen3vl} and Molmo2-4B~\citep{molmo2} on the $1{,}469$ VSTAT questions whose videos are still available online. The baseline follows the official lmms-eval protocol with $64$ evenly sampled frames, and both methods keep its frame budget and resolution. Scores are accuracy for multiple-choice questions and mean relative accuracy (MRA) for numeric ones.

\paragraph{Approach.}

Even sampling spreads the frame budget uniformly, whereas the evidence for a question is often concentrated in a short interval of the video. Similar to query-adaptive methods~\citep{wang2025avp,wang2025videotree}, we let the model indicate where it needs to look, but in a single step and within the same budget. The model is shown every other baseline frame and asked which quarter of the video it needs to see in more detail, with a fifth option for the whole video. From the probabilities $p_A,\dots,p_E$ of the five options, each quarter $q$ receives the weight $w_q \propto p_q + p_E/4$, and the remaining $32$ frames are placed in proportion to these weights. A confident model thus sees most of its frames in one quarter, while an uncertain one stays close to even sampling. The question is then asked again on the new frames.

\paragraph{Results.}

As shown in \cref{tab:frames}, adaptive frame selection improves Qwen3-VL by $1.4$ points, whereas Molmo2 remains at the level of the baseline. The two models also differ in how they distribute the weight. Qwen3-VL places more than $90\%$ of it on a single quarter for nearly a third of the questions, so its frames often change substantially. Molmo2 rarely commits to one quarter and favours the last quarter for most questions regardless of what they ask, so its frames are moved without a consistent relation to the question, and the gains and losses across tasks cancel out.
\section{Counting by Parts}
\label{sec:counting}

Many numeric questions in VSTAT ask how often a short event occurs during a clip, such as the number of hits in a rally. Answering in a single pass requires the model to detect every event across $64$ frames and keep a running total, and even with adaptive frames Qwen3-VL scores only $13.1$ on tennis. We therefore let the model count within short parts of the video and combine the partial counts outside the model.

\paragraph{Routing}
A rule on the question text first selects the numeric questions that count events accumulated over time. The model then judges from the question alone whether it counts quick strikes, such as a racket or foot hitting a ball or a punch, with counts of results such as goals and made shots explicitly excluded. The question is asked twice with the two options in swapped order to cancel a preference for one answer letter, and it is routed when the averaged probability exceeds $0.5$.

\paragraph{Counting}
The $64$ frames from \cref{sec:frame_selection} are divided into $K \le 8$ consecutive parts, with boundaries placed by dynamic programming where consecutive frames differ least, so that a swing is rarely split. For each part $k$, the model is asked to count only the events within it, and instead of its generated answer we read the probabilities of the digits $0$ to $9$, which give a distribution $P_k(n)$ over the count in that part. The total is the sum of the part counts, and if the parts are treated as independent, its distribution is the convolution of the part distributions, computed one part at a time:
\begin{equation}
  P_{1:k}(n) = \sum_{m} P_{1:k-1}(n - m)\, P_k(m), \quad k = 2, \dots, K.
\end{equation}
In this way $P_{1:K}$ keeps the uncertainty of every part instead of committing to the most likely count in each. We answer with the count that maximises the expected score under the benchmark metric,
\begin{equation}
  \hat{c} = \arg\max_{c} \sum_{n} P_{1:K}(n)\, \mathrm{MRA}(c, n).
\end{equation}
Questions that are not routed keep their answer from \cref{sec:frame_selection}.

\begin{table}[tb]
\centering\small
\begin{minipage}[t]{0.48\linewidth}
\centering\footnotesize\setlength{\tabcolsep}{3pt}
\begin{tabular}{lcccc}
\toprule
Frames & All & MC & Num. & $\Delta$ \\
\midrule
\multicolumn{5}{l}{\textit{Qwen3-VL-4B}} \\
\quad even     & $30.63$ & $30.81$ & $30.52$ & \\
\quad adaptive & $\mathbf{32.00}$ & $\mathbf{31.95}$ & $\mathbf{32.03}$ & $+1.38 \pm 1.32$ \\
\addlinespace[2pt]
\multicolumn{5}{l}{\textit{Molmo2-4B}} \\
\quad even     & $35.10$ & $\mathbf{35.16}$ & $35.06$ & \\
\quad adaptive & $\mathbf{35.15}$ & $34.97$ & $\mathbf{35.24}$ & $+0.05 \pm 1.21$ \\
\bottomrule
\end{tabular}
\caption{Results of frame selection on all 1,469 questions. $\Delta$ is the mean per-question change over even sampling with its 95\% interval.}
\label{tab:frames}
\end{minipage}\hfill
\begin{minipage}[t]{0.48\linewidth}
\centering\footnotesize\setlength{\tabcolsep}{1.5pt}
\begin{tabular}{lcccc}
\toprule
Method & All & Num. & Routed & $\Delta$ \\
\midrule
\multicolumn{5}{l}{\textit{Qwen3-VL-4B}} \\
\quad adaptive & $32.00$ & $32.03$ & $22.1$ & \\
\quad + counting & $\mathbf{33.14}$ & $\mathbf{33.81}$ & $\mathbf{37.6}$ & $+1.14 \pm 0.74$ \\
\addlinespace[2pt]
\multicolumn{5}{l}{\textit{Molmo2-4B}} \\
\quad adaptive & $35.15$ & $35.24$ & $21.1$ & \\
\quad + counting & $\mathbf{35.62}$ & $\mathbf{35.99}$ & $\mathbf{26.9}$ & $+0.48 \pm 0.88$ \\
\bottomrule
\end{tabular}
\caption{Results of counting by parts on top of adaptive frames. Routed is the score on the questions counted by parts, and $\Delta$ is the change over adaptive frames.}
\label{tab:counting}
\end{minipage}
\end{table}

\Cref{tab:counting} shows that counting by parts improves both models. For Qwen3-VL, the score on the routed questions rises from $22.1$ to $37.6$, and together with frame selection the model gains $2.5$ points over the baseline. The four tasks that count strikes all improve substantially, while the losses come from basketball and soccer questions that pass the routing step despite counting made shots or goals. Whether a shot succeeds can rarely be judged within a short part, and the model tends to report one in almost every part, which inflates the total. Molmo2 shows the same pattern with larger differences in both directions. Counting by parts is therefore effective when each event can be recognised within a few frames, and its main weakness lies in the routing step.
\section{Ablations}
\label{sec:ablations}

\begin{wraptable}{r}{0.42\linewidth}
\vspace{-10pt}
\centering
\small
\begin{tabular}{lc}
\toprule
Condition & Overall \\
\midrule
Full (frames + counting) & 33.1 \\
No frame choosing        & 31.4 \\
No counting by parts     & 31.4 \\
Direct-64 baseline       & 30.6 \\
\bottomrule
\end{tabular}
\caption{Leave-one-out ablations of adaptive frame selection and counting by parts
on Qwen3-VL-4B (VSTAT evaluation set).}
\label{tab:leave_one_out}
\end{wraptable}
\paragraph{Leave-one-out on frame selection and counting.}

To check that neither step in Secs.~\ref{sec:frame_selection} and~\ref{sec:counting} is redundant,
we run leave-one-out ablations on Qwen3-VL-4B over the VSTAT evaluation set ($n {=}1462$).
The full system uses adaptive frame selection and counting by parts.
Each ablation disables exactly one of these modules.

Removing either component lowers the overall score, so both add-ons contribute.
Both ablated variants remain above the Direct-64 baseline.

\section{Conclusion}
\label{sec:conclusion}

Grounded tracking can solve motion-heavy tasks such as shell games when objects are sampled densely enough. Without external trackers, query-adaptive frame selection and counting by parts give smaller but consistent gains on Qwen3-VL-4B, especially on strike-counting questions, while Molmo2 benefits less from the same frame policy. Ablations support these findings: adaptive frames and counting by parts each contribute. Overall, visual state tracking improves when models receive better temporal evidence or explicit object-state estimates, applied where they match the question.

\bibliographystyle{styles/iclr2027_conference}
\bibliography{references}

\end{document}